\documentclass[11pt]{article}

\usepackage[preprint]{acl}

\usepackage{times}
\usepackage{latexsym}

\usepackage[T1]{fontenc}
\usepackage{amssymb}
\usepackage{amsmath}

\usepackage{booktabs}
\usepackage{multirow}
\usepackage[table]{xcolor}
\usepackage{graphicx}
\usepackage{subcaption}
\definecolor{lightblue}{RGB}{224, 240, 255}
\usepackage[utf8]{inputenc}

\usepackage{microtype}

\usepackage{inconsolata}

\usepackage{graphicx}

\title{Beyond Point-wise Matching: Diversity-Aware Data Selection for Instruction Tuning via Gradient Subspace Optimization}

\author{
 \textbf{Jiyu Tian\textsuperscript{1,2}},
 \textbf{Jiyuan Gan\textsuperscript{2}},
 \textbf{Runfa Zhang\textsuperscript{3}},
 \textbf{Mingchu Li\textsuperscript{2}}
\\
 \textsuperscript{1}Nanyang Technological University,
 \textsuperscript{2}Dalian University of Technology,
 \textsuperscript{3}Shanxi University,
}

\begin{document}
\maketitle
\begin{abstract}
Targeted data selection is crucial for improving the performance of instruction tuning. Existing gradient-based selection methods can effectively estimate sample importance, yet they suffer from either validation gradient distribution shift in influence estimation or the point-wise ranking strategy that neglects sample diversity. To address these issues, we propose GSO-DDS, a \textbf{D}iverse \textbf{D}ata \textbf{S}election framework based on \textbf{G}radient \textbf{S}ubspace \textbf{O}ptimization. Specifically, during the influence estimation stage, we construct an augmented gradient matrix by applying controlled perturbations to validation gradients and obtain a more stable gradient representation to measure the alignment between training samples and the target task. Furthermore, we reformulate traditional point-wise ranking as diversity-aware set optimization, introduce a Facility Location function to measure the coverage of candidate data, and adopt a greedy algorithm to maximize marginal gains, reducing data redundancy while preserving high influence. Experiments on multiple benchmarks, including MMLU, TyDiQA, and BBH, demonstrate that GSO-DDS outperforms existing state-of-the-art data selection methods under the same data budget. With only 5\% of the instruction data, GSO-DDS still achieves better task performance, demonstrating its effectiveness for efficient instruction tuning. We will release the Code upon acceptance.
\end{abstract}

\section{Introduction}

Large Language Models (LLMs) can substantially improve their adaptability to downstream tasks through instruction tuning \cite{selectllm,tama,ilsurvey}. Conventional instruction tuning typically relies on large and diverse datasets to ensure broad task coverage \cite{flan,tulu,selfinstruct}. However, recent studies indicate that data quality and task relevance are more critical than data volume, and a small set of high-quality instruction data can achieve performance comparable to or even surpass that of massive unfiltered datasets \cite{lima,less,approxless,iprox}. Therefore, automatically selecting an effective subset from large instruction data has become an important research problem for improving training efficiency and model performance.

Targeted data selection methods aim to identify the most contributive training samples under limited data budgets according to target tasks \cite{less, scar, ilsurvey}. Due to the large parameter scale of LLMs, directly optimizing the training subset is infeasible. Existing approaches therefore estimate training sample influence on the target task through gradient information \cite{less, g2is,bids, iprox, gist}. LESS \cite{less} first introduces gradient alignment to measure the relationship between training samples and target tasks, enabling large-scale instruction data selection. LoGra \cite{logra} improves the scalability of influence estimation by exploiting gradient structures through efficient projection. GIST \cite{gist} extracts a task-specific low-rank subspace from validation gradients via singular value decomposition (SVD) and performs selection in the projected gradient space. Despite different gradient transformations, these methods still rely on validation gradients to construct task representations and select samples based on individual influence scores.

However, existing data selection methods still suffer from two limitations. First, they typically assume that a limited validation set accurately represents the target distribution \cite{dsir}. In practice, validation sets are often affected by limited scale, templated expressions, and construction biases \cite{falsepromise}, causing validation gradients to contain unstable or task-irrelevant directions. Consequently, gradient subspaces learned from empirical validation distributions may be sensitive to gradient distribution shifts, reducing the generalization ability of selected data \cite{less}. Moreover, most methods rely on pointwise ranking, in which candidate samples are independently scored without considering interactions among samples. When high-influence samples share similar semantics or gradient directions, such strategies tend to select redundant subsets, limiting the coverage of diverse capabilities under constrained data budgets \cite{deita, ji2s, bids}.

To address these limitations, we propose GSO-DDS, a robust and diversity-aware data selection framework for instruction tuning. Specifically, to mitigate validation distribution bias, we introduce controlled perturbations to validation gradients and optimize a distributionally robust objective to learn a stable task-specific gradient subspace, improving gradient alignment between training samples and target tasks. Furthermore, to reduce redundancy from point-wise ranking, we reformulate data selection as a diversity-aware optimization problem, leveraging a Facility Location function to measure subset coverage and a greedy algorithm to maximize marginal gains, enhancing diversity while preserving influential samples. We conduct extensive experiments on MMLU \cite{mmludata}, TyDiQA \cite{TyDiQAdata}, and BBH \cite{bbhdata}. Experimental results demonstrate that GSO-DDS consistently outperforms state-of-the-art (SOTA) data selection methods \cite{less, rdsp, gist} under the same data budget and achieves comparable performance to full-data training with only 5\% of instruction data. Our main contributions are summarized as follows.

\begin{enumerate}
    \item We reveal the previously overlooked issue of validation distribution bias in existing targeted data selection methods and propose a gradient subspace optimization approach to learn a more stable task-specific gradient representation.

    \item We identify the data homogeneity caused by pointwise selection strategies that ignore interactions among samples, and develop a set-level selection framework based on submodular maximization to improve data diversity while preserving highly influential samples.

    \item We conduct extensive experiments on multiple LLMs and benchmarks. Experiment results demonstrate the effectiveness and efficiency of GSO-DDS and provide a new solution for targeted data selection in instruction tuning.
\end{enumerate}

\section{Related Work}
\subsection{Instruction Fine-Tuning}
Instruction fine-tuning trains pretrained LLMs on instruction-response pairs to improve instruction following and task adaptation \cite{flan,instructgpt,lorapre}. At the data level, FLAN \cite{flan} improves generalization to unseen tasks through large-scale multitask instruction tuning. 
InstructGPT \cite{instructgpt} combines supervised fine-tuning with reinforcement learning from human feedback to align model outputs with human preferences.
LIMA \cite{lima} further argues that instruction tuning mainly teaches interaction formats and behavioral patterns because pretrained models already encode substantial knowledge. At the model level, the high cost of full-parameter fine-tuning has motivated parameter-efficient approaches. LoRA \cite{lora} updates low-rank adaptation matrices while achieving performance comparable to full fine-tuning, and QLoRA \cite{qlora} combines LoRA with low-bit quantization to reduce resource requirements. Recent work also improves efficiency through gradient optimization. 
LoRA-One \cite{loraone} shows its gradient updates align with singular subspaces of the one-step full gradient, and uses spectral initialization to align adapters from the start, whereas LoRA-Pre \cite{lorapre} compresses momentum matrices through low-rank decomposition.

As instruction tuning datasets continue to grow, training cost and data utilization become increasingly important. Therefore, selecting high-value instruction data under limited budgets is essential for efficient instruction tuning.

\subsection{Target Data Selection}
Targeted data selection aims to identify a compact and effective subset from large-scale instruction tuning datasets, reducing training costs while improving model performance \cite{selfinstruct,g2is,ji2s,grape,miwv}. LIMA \cite{lima} first demonstrates that carefully curated high-quality data can match or surpass large unfiltered datasets. DEITA \cite{deita} and SCAR \cite{scar} subsequently select data through model-based quality assessment, while T-SHIRT \cite{tshirt} improves scoring robustness by incorporating token-level information and neighborhood consistency. However, these quality-based methods do not explicitly model relationships among samples and may select redundant data. Recent work therefore increasingly adopts gradient-based selection to improve task relevance. LESS \cite{less} uses gradient similarity to retrieve samples aligned with target gradients. BIDS \cite{bids} reduces bias toward high-influence tasks through score normalization and iterative selection. MIWV \cite{miwv} quantifies the instruction importance via loss difference with/without in-context examples, and prioritizes challenging samples for fine-tuning. IPROX \cite{iprox} improves scalability using influence-preserving proxy models with low-rank compression and gradient alignment. GIST \cite{gist} further extracts task-specific low-rank subspaces through SVD and performs selection based on projected gradient alignment.

However, existing gradient-based methods rely on fixed validation gradients to represent target tasks, making them vulnerable to validation distribution bias. Moreover, point-wise ranking selects samples independently and therefore struggles to balance subset coverage and diversity.

\section{Problem Formulation}
Let the candidate training dataset be
$\mathcal{D}=\{z_i\}_{i=1}^{|\mathcal{D}|}$ and the target-task validation set be $\mathcal{V}=\{v_j\}_{j=1}^{|\mathcal{V}|}$, where each sample $z_i=(x_i,y_i)$ consists of an instruction and its corresponding response. Given a budget $k\ll|\mathcal{D}|$, targeted data selection aims to find a subset $\mathcal{S}\subseteq\mathcal{D}$ with $|\mathcal{S}|=k$ such that the target LLM parameters $\theta_{\mathcal{S}}$ fine-tuned on this subset minimize the validation loss:

\begin{equation}
\mathcal{S} = \arg\min_{\mathcal{S} \subseteq \mathcal{D}, |\mathcal{S}| = k} \mathcal{L}(\mathcal{V}; \theta_{\mathcal{S}})
\end{equation}

However, directly solving this optimization problem is infeasible at the scale of LLMs. Existing approaches \cite{less,approxless,bids,ji2s,logra,iprox,gist} therefore construct tractable surrogate objectives through gradient-based influence estimation. Let $g_i=\nabla_{\theta}\ell(z_i;\theta)$ and $g_{v_j}=\nabla_{\theta}\ell(v_j;\theta)$ denote the gradients of training sample $z_i$ and validation sample $v_j$, respectively. A common point-wise influence score $w_i$ and the corresponding subset $\mathcal{S}^{*}$ are defined as:

\begin{equation}
\mathcal{S}^{*}=\arg\max_{\substack{\mathcal{S}\subseteq\mathcal{D},|\mathcal{S}|=k}}
\sum_{z_i\in\mathcal{S}} w_i,
w_i=\max_{v_j\in\mathcal{V}}
\cos(g_i,g_{v_j})
\end{equation}

where $\cos(\cdot,\cdot)$ denotes cosine similarity, and the final subset $\mathcal{S}^{*}$ consists of the $k$ samples with the high quality. Our goal is to identify $\mathcal{S}^{*}$ with $|\mathcal{S}^{*}|=k$ that best improves LLM performance on $\mathcal{V}$.

\section{Methodology}

\begin{figure*}
\centering
\includegraphics[width=0.98\linewidth]{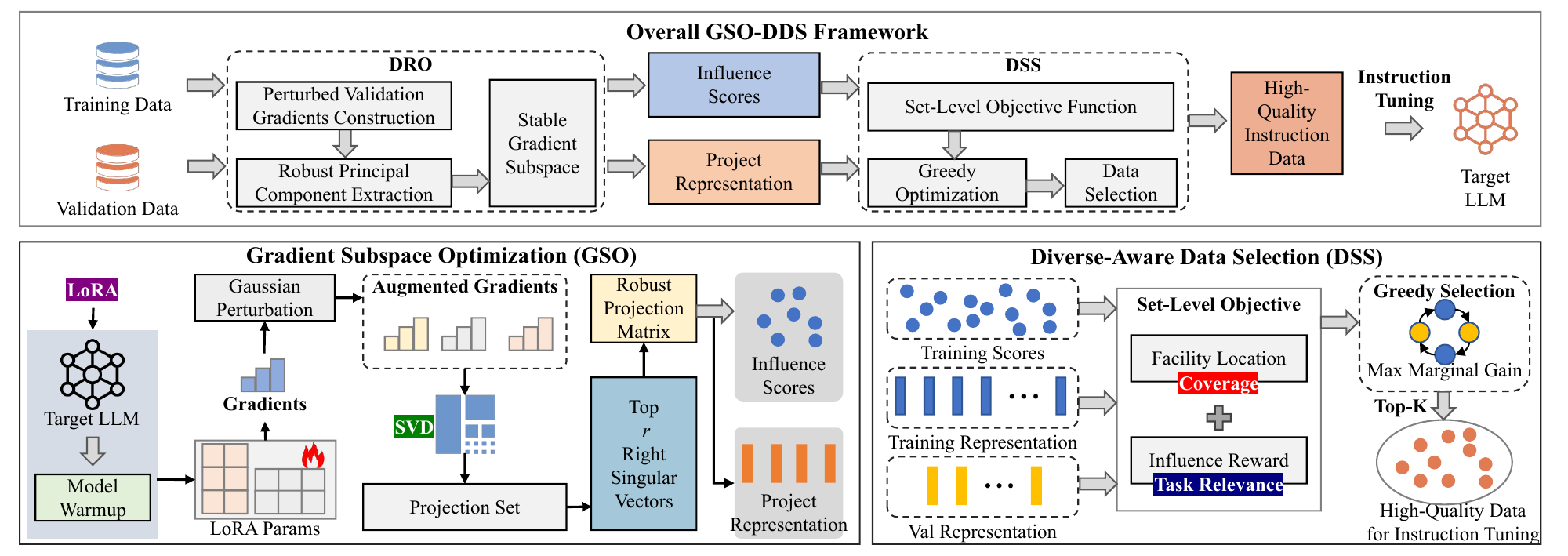}
\caption{Overview of the GSO-DDS approach. \textbf{Step 1:} the \textbf{GSO} augments validation gradients with Gaussian perturbations and applies SVD to construct a stable influence score and project representation. \textbf{Step 2:} the \textbf{DDS} combines robust influence scores and representation with a Facility Location objective and greedily selects samples with the largest marginal gains. Finally, the generated high-quality subset is used for instruction tuning.} 
\label{framework}
\end{figure*}

\subsection{Gradient Subspace Optimization}
\label{GSO}
Existing gradient-based methods construct target-task representations from validation gradients, either directly or through gradient transformations, implicitly assuming that the validation distribution $\mathbb{P}_{\mathcal{V}}$ represents the true task distribution $\mathbb{P}_{\mathrm{task}}$. However, validation bias may cause these representations to capture superficial directions. To address this issue, we introduce GSO into task-specific subspace construction. GSO assumes that the true task distribution may deviate from the empirical validation distribution within a bounded neighborhood and simulates such shifts to extract stable gradient directions.

\subsubsection{Perturbed Validation Gradients} 
We first warm up the model and use it \cite{less} to compute the gradient vector $g_{v_j}$ for each sample, forming the validation gradient matrix
$G_{\mathcal{V}}\in\mathbb{R}^{|\mathcal{V}|\times d_{\theta}}$,
where $d_{\theta}$ is the dimension of trainable parameters. Considering the potential deviation between the true task distribution and the empirical validation distribution, we assume that the true distribution lies within a Wasserstein ball of radius $\rho$ centered at the empirical distribution $\hat{\mathbb{P}}_{\mathcal{V}}$, i.e.,
$\mathbb{P}_{\mathrm{task}}\in\mathcal{B}_{\rho}(\hat{\mathbb{P}}_{\mathcal{V}})$,
where $\rho$ controls the allowable degree of gradient variation. Wasserstein ball can be viewed as an uncertainty region in the space of probability distributions, with the current validation distribution as the center and the radius reflecting the tolerance for its reliability \cite{certify}. While the true distribution may not exactly match the validation set, we assume that its deviation is bounded. To simulate possible variations of the validation distribution within this region, we add $\mathrm{T}$ sets of independent Gaussian noise to $G_{\mathcal{V}}$, constructing multiple slightly shifted validation gradients:

\begin{equation}
G_{\mathcal{V}}^{(t)}=G_{\mathcal{V}}+\epsilon_t,\quad t=1,2,\dots,\mathrm{T}
\end{equation}

where Gaussian noise $\epsilon_t\in\mathbb{R}^{|\mathcal{V}|\times d_{\theta}}$ and
$\epsilon_{t,j}\sim\mathcal{N}(0,\sigma^2 I_{d_{\theta}})$ denotes the
perturbation applied to the $j$-th validation gradient. By replicating the original validation gradients and adding small noise, we generate multiple validation gradient sets with slight distributional deviations to approximate potential changes in the true task distribution. 
Notably, instead of solving a Wasserstein distributionally robust optimization objective directly, we approximate validation uncertainty via perturbation-augmented gradient subspaces, capturing stable directions under distribution shifts \cite{certify}.

\subsubsection{Robust Principal Component Extraction}
We concatenate the original validation gradient matrix with the $\mathrm{T}$ perturbed validation gradient matrices to construct the augmented matrix:

\begin{equation}
\tilde{G}_{\mathcal{V}} = \big[G_{\mathcal{V}};\; G_{\mathcal{V}}^{(1)};\; \dots;\; G_{\mathcal{V}}^{(\mathrm{T})}\big] \in \mathbb{R}^{(\mathrm{T}+1)|\mathcal{V}|\times d_{\theta}}
\end{equation}

Here, each $G_{\mathcal{V}}^{(t)}$ represents a perturbed validation gradient set generated from the original validation set. Therefore, $\tilde{G}_{\mathcal{V}}$ aggregates the original gradients and $T$ perturbed versions, representing multiple plausible validation gradient distributions. The augmented matrix $\tilde{G}_{\mathcal{V}}$ incorporates multiple possible validation distribution states, thereby reducing the influence of bias from a single empirical validation distribution. To overcome the geometric limitation of the diagonal approximation in LESS \cite{less}, GIST \cite{gist} extracts coupled principal directions from validation gradients via SVD while reducing storage overhead through single-checkpoint computation. We therefore perform SVD on the augmented matrix:

\begin{equation}
\tilde{G}_{\mathcal{V}}=\tilde{\mathrm{U}}\tilde{\Sigma}\tilde{\mathrm{V}}^{\top}
\end{equation}

By sorting the singular values in descending order, we retain the right singular vectors corresponding to the $r$ largest singular values to form the robust projection matrix, and the directions remain stable across different perturbed validation distributions and serve as the basis of the robust task subspace. Unlike the original GIST that directly extracts principal components from a single validation set, our approach seeks stable directions shared across multiple plausible validation distributions, thereby reducing the influence of dataset-specific bias and enhancing the robustness of the subspace.

\subsubsection{Stable Gradient Subspace}
Given the $\tilde{G}_{\mathcal{V}}$, we construct the robust projection matrix $\tilde{\Pi}=\tilde{V}_{:,1:r}^{\top}\in\mathbb{R}^{r\times d_{\theta}}$ using the first $r$ right singular vectors, where the matrix $\tilde{\Pi}$ projects the original high-dimensional gradients into the robust task-specific subspace. For each candidate training sample $z_i$ and validation sample $v_j$, we obtain the low-dimensional representations $\tilde{h}_i=\tilde{\Pi}g_i$ and $\tilde{h}_{v_j}=\tilde{\Pi}g_{v_j}$. We then compute the gradient influence matching score between training and validation samples in this stabilized feature space:

\begin{equation}
\tilde{w}_i=\max_{v_j\in\mathcal{V}}\cos(\tilde{h}_i,\tilde{h}_{v_j})
\end{equation}

Since the influence matching is performed in the subspace composed of robust principal components, training samples are no longer selected based on format features of the validation set, but rather on task-relevant gradient directions that remain stable across perturbed distributions, achieving a transformation from original features to perturbed augmentation, then to robust principal components, and finally to stabilized matching. Therefore, the GSO module outputs both the robust projected representation $\tilde{h}_i$ and the corresponding influence score $\tilde{w}_i$ for each candidate sample. Since matching is performed in a subspace learned from the original and perturbed validation gradients, these outputs are less sensitive to validation-specific bias and provide more stable task-relevance signals for subsequent diversity-aware selection.

\subsection{Diversity-Aware Data Selection}
\label{dds}
Existing gradient-based data selection methods typically estimate the contribution of each candidate sample independently and perform Top-$k$ selection based on individual scores. However, such point-wise selection strategies fail to model the interactions among samples. When the candidate pool contains a large number of semantically or gradient-wise similar samples, these strategies tend to select homogeneous data, leading to over-coverage of high-influence directions while excluding samples with complementary information but relatively lower influence scores, ultimately reducing the diversity of the selected subset and harming model generalization. To address this issue, we reformulate data selection as a set-level optimization problem that explicitly accounts for the interactions among samples.

\subsubsection{Set-Level Objective Function.}
In the robust gradient subspace $\tilde{\Pi}$, each training sample is represented as a stabilized low-dimensional feature $\tilde{h}_i$, with its corresponding influence score denoted as $\tilde{w}_i$. We define the following set-level objective function:

\begin{equation}
    \mathcal{F}(\mathcal{S})
    =
    \sum_{i\in\mathcal{S}}
    \tilde{w}_i
    +
    \lambda
    \sum_{p\in\mathcal{D}}
    \max_{i\in\mathcal{S}}
    \cos(\tilde{h}_p,\tilde{h}_i)
\end{equation}

where $\lambda>0$ is a balancing coefficient, the first term is a facility location function that measures the coverage of the selected subset $\mathcal{S}$ over the candidate data pool and the second term preserves the influence information between training samples and the target task. Since the facility location term is monotone submodular and the influence term is modular, their weighted sum remains monotone submodular \cite{similar}. Maximizing $ \mathcal{F}(\mathcal{S})$ is equivalent to selecting a training subset that simultaneously achieves high task relevance, strong coverage, and low redundancy.

\subsubsection{Greedy Optimization for Diversity-aware Selection}
Maximizing a monotone submodular function is NP-hard \cite{np1}. We adopt the standard greedy algorithm \cite{greedy} to optimize the objective, which starts with an empty set and iteratively selects the candidate sample that provides the largest marginal gain. Given the current selected set $\mathcal{S}$, the marginal gain of adding sample $i$ is defined as:

\begin{equation}
\begin{split}
    \Delta(i \mid \mathcal{S})
    &=  \mathcal{F}(\mathcal{S}\cup\{i\})- \mathcal{F}(\mathcal{S}) \\
    &= \tilde{w}_i
    + \lambda \sum_{p\in\mathcal{D}}
    \max\Bigl(0,\; \cos(\tilde{h}_p,\tilde{h}_i) \\
    &\qquad\qquad - \max_{j\in\mathcal{S}} \cos(\tilde{h}_p,\tilde{h}_j)\Bigr)
\end{split}
\label{equal}
\end{equation}

where the first term $\tilde{w}_i$ represents the modular influence score of the candidate sample, and the second term governed by $\lambda$ represents the additional spatial coverage gain brought by adding it. When the candidate sample is highly similar to samples already in the selected set $\mathcal{S}$, its marginal contribution to the coverage term approaches zero, effectively reducing the diversity reward and preventing the selection of redundant samples. However, directly computing Eq. (\ref{equal}) requires recalculating the similarities between candidate samples and all selected samples in each iteration, incurring high computational cost. To improve efficiency, we maintain the maximum similarity between each candidate sample and the current selected set, and update it incrementally to avoid redundant computation. Based on this strategy, the marginal gain can be equivalently expressed as:

\begin{equation}
    \Delta(i \mid \mathcal{S})
    =\tilde{w}_i+
    \lambda
    \sum_{p\in\mathcal{D}}
    \max(0,\cos(\tilde{h}_p,\tilde{h}_i)-\mathrm{M}_p)
\end{equation}

Here, $\mathrm{M}_p$ denotes the maximum similarity between candidate sample $p$ and the current selected set. In each iteration, we select the sample with the largest marginal gain and update only the similarity statistics affected by the newly added sample. 
The complete selection process starts with an empty set and iteratively computes marginal gains and selects the best candidate until the data budget $|\mathcal{S}|=k$ is met. Since $F(\mathcal{S})$ is monotone submodular, the greedy algorithm enjoys the classical approximation guarantee:

\begin{equation}
     \mathcal{F}(\mathcal{S}_{\mathrm{greedy}})
    \geq
    (1-\frac{1}{e})\mathcal{F}(\mathcal{S}^{*})
\end{equation}
where $\mathcal{S}^{*}$ denotes the optimal subset. This optimization strategy preserves high-influence training samples while reducing data redundancy, improving both coverage and diversity of the selected instruction tuning subset.

\subsection{Overall Pipeline}
\label{overallpipeline}

GSO-DDS mainly comprises two stages: the gradient subspace optimization stage that constructs a stable task-specific gradient subspace, followed by the diversity-aware selection stage that leverages the resulting robust representations to select the final training subset. 

In the first stage, we perform warmup on the validation set $\mathcal{V}$ using the target model $\theta_{\mathrm{warm}}$, collect the gradients $g_{v_j}$, and form the gradient matrix $G_{\mathcal{V}}$, where $d_{\theta}$ denotes the trainable parameter dimension. Given the noise standard deviation $\sigma$ and augmentation number $\mathrm{T}$, we generate independent perturbation matrices $\epsilon_t$ to augment the gradients. We then perform SVD on the augmented gradient matrix, and construct the robust projection matrix $\tilde{\Pi}$ from the first $r$ right singular vectors. For each candidate sample $z_i$, we compute its gradient $g_i$ and obtain its robust representation $\tilde{h}_i$, and the original validation gradients are similarly projected as $\tilde{h}_{v_j}$. Note that the perturbed gradients are used only to learn $\tilde{\Pi}$, while the influence score estimation $\tilde{w}_i$ relies entirely on the original validation samples. 
In the second stage, the robust representations $\tilde{h}_i$ and influence scores $\tilde{w}_i$ are used to optimize the set-level objective $\mathcal{F}(\mathcal{S})$. Starting from an empty set, the greedy algorithm repeatedly selects the candidate sample with the largest marginal gain until the data budget $|\mathcal{S}|=k$ is reached, yielding the final selected subset $\mathcal{S}_{\mathrm{greedy}}$ for instruction tuning.


\section{Experiments}

\begin{table*}[t]
\centering
\setlength{\tabcolsep}{8pt}
\footnotesize
\begin{tabular}{c|c|ccccccc}
\hline
Model & Dataset & Base & Full & Rand & RDS+ & LESS & GIST & GSO-DDS \\
\hline
\multirow{4}{*}{Qwen2.5-1.5B}
& MMLU 
& 62.0 & 62.3 & 61.5$\pm$0.3 & 62.4$\pm$0.2 
& 62.2$\pm$0.2 & 62.9$\pm$0.6 
& \cellcolor{blue!15}63.5$\pm$0.7 \\
& TyDiQA
& 57.8 & 59.9 & 55.6$\pm$0.3 & 56.2$\pm$0.3
& \cellcolor{green!15}61.4$\pm$0.8 & 61.2$\pm$0.5
& 61.3$\pm$0.3 \\
& BBH
& 43.8 & 44.0 & 43.0$\pm$0.4 & 39.0$\pm$0.6
& 43.2$\pm$0.5 & 44.1$\pm$0.4
& \cellcolor{blue!15}45.5$\pm$0.4 \\
& Avg. $\Delta$
& +0.0 & +0.9 & -1.2 & -2.0
& +1.1 & +1.5
& \cellcolor{blue!15}+2.2 \\
\hline

\multirow{4}{*}{Llama3.2-3B}
& MMLU
& 53.9 & 55.2 & 53.2$\pm$0.4 & 51.9$\pm$0.2
& 56.5$\pm$0.6 & 56.1$\pm$0.4
& \cellcolor{blue!15}58.8$\pm$0.8 \\
& TyDiQA
& 60.4 & 66.6 & 64.1$\pm$0.4 & 62.6$\pm$0.5
& 67.1$\pm$0.8 & \cellcolor{green!15}69.2$\pm$0.3
& 68.6$\pm$0.3 \\
& BBH
& 45.5 & 47.8 & 45.1$\pm$0.2 & 45.1$\pm$0.4
& 46.1$\pm$0.7 & 48.0$\pm$0.5
& \cellcolor{blue!15}49.5$\pm$0.6 \\
& Avg. $\Delta$
& +0.0 & +3.3 & +0.9 & -0.1
& +3.3 & +4.5
& \cellcolor{blue!15}+5.7 \\
\hline

\multirow{4}{*}{Llama2-7B}
& MMLU
& 45.6 & 51.6 & 46.5$\pm$0.5 & 46.1$\pm$0.6
& 50.2$\pm$0.5 & 51.2$\pm$0.7
& \cellcolor{blue!15}51.8$\pm$0.7 \\
& TyDiQA
& 46.4 & 54.0 & 52.7$\pm$0.4 & 51.0$\pm$0.3
& \cellcolor{green!15}56.2$\pm$0.7 & 55.8$\pm$0.6
& \cellcolor{green!15}56.2$\pm$0.5 \\
& BBH
& 38.3 & 43.2 & 38.9$\pm$0.5 & 39.0$\pm$0.7
& 41.5$\pm$0.6 & 41.8$\pm$0.8
& \cellcolor{blue!15}42.5$\pm$0.5 \\
& Avg. $\Delta$
& +0.0 & +6.2 & +2.6 & +1.9
& +5.9 & +6.2
& \cellcolor{blue!15}+6.7 \\
\hline
\end{tabular}
\caption{Performance Comparison of Different Data Selection Methods.}
\label{tab:main_results}
\end{table*}

\subsection{Datasets}
\paragraph{Training Dataset.}
Following \cite{less, gist}, we use a training pool of approximately 270,000 instruction-response pairs collected from diverse public instruction-tuning datasets, which cover diverse task types, data formats, and reasoning capabilities. Specifically, the training data consist of FLAN V2 \cite{flandata}, Chain-of-Thought data \cite{cotdata}, DOLLY \cite{dollydata}, and OpenAssistant \cite{openassistantdata}, providing broad task coverage and substantial data diversity. We exclude domain-specific data directly associated with the target tasks. Thus, the model must select effective subsets from large-scale general instruction data to improve specific target capabilities. 

\paragraph{Validation Dataset.}
We evaluate data selection methods on MMLU \cite{mmludata}, TyDiQA \cite{TyDiQAdata} \cite{bbhdata}, and BBH. MMLU measures general knowledge across domains including mathematics, history, computer science, and law. TyDiQA evaluates cross-lingual generalization through multilingual question answering across diverse languages and linguistic structures. BBH contains challenging reasoning tasks from BIG-Bench and evaluates complex reasoning ability. Each benchmark includes multiple subtasks and a small set of few-shot examples for constructing the validation set. See Appendix A for more details.

\subsection{Baselines}
To evaluate the data selection capability of GSO-DDS for targeted instruction tuning, we compare it with several representative methods. We conduct experiments on three base models with different scales, including Qwen2.5-1.5B, Llama3.2-3B, and Llama2-7B. Compared methods include Base, Full, Rand, RDS+ \cite{rdsp}, LESS \cite{less}, and GIST \cite{gist}. Base denotes the pretrained model without instruction tuning, while Full denotes the model trained on the complete instruction dataset. Rand randomly samples training examples, and RDS+ performs selection based on representation similarity. LESS and GIST are targeted data selection methods based on influence estimation and gradient subspace alignment, respectively. All methods are evaluated under the same data budget.

\subsection{Experimental Setup}
All experiments are conducted on a workstation with eight NVIDIA L40 GPUs with 48 GB memory each, an Intel Xeon Gold 6326 CPU, and 503 GB RAM. The software environment uses Ubuntu 22.04, CUDA 12.6, Python 3.9.21, and PyTorch 2.6.0. We fine-tune all models with LoRA for four epochs using a batch size of 128, linear warmup followed by cosine decay, and a peak learning rate of $2 \times 10^{-5}$. We set the LoRA rank to 128, $\alpha$ to 512, and dropout to 0.1. Each experiment is repeated three times for stability. Full details are provided in Appendix B.

\subsection{Main Results}
Table~\ref{tab:main_results} evaluates GSO-DDS for targeted instruction data selection. GSO-DDS achieves the largest average gains over Base across all models, improving performance by 6.7 points on Llama2-7B, 5.7 on Llama3.2-3B, and 2.2 on Qwen2.5-1.5B, which demonstrates consistent effectiveness across different model scales.

Full generally improves over Base but does not always outperform carefully selected subsets. For example, on BBH with Llama3.2-3B, Full obtains 47.8, compared with 48.0 for GIST and 49.5 for GSO-DDS, suggesting that using all data may introduce redundancy or noise. Rand exhibits unstable performance and usually trails Full, highlighting the importance of selection quality. RDS+, which relies on representation similarity, performs weakly overall. On BBH with Qwen2.5-1.5B, it achieves only 39.0, substantially below Rand at 43.0, indicating that semantic similarity does not necessarily reflect training utility. LESS generally outperforms Rand and RDS+ but varies across tasks. Furthermore, LESS obtains 43.2 on BBH with Qwen2.5-1.5B, close to Rand at 43.0, while performing strongly on MMLU with Llama3.2-3B. GIST improves performance in most settings through low-rank gradient alignment, but remains below LESS on TyDiQA with Qwen2.5-1.5B and Llama2-7B. In contrast, GSO-DDS achieves the best or nearly best results across all settings, with particularly clear improvements on MMLU and BBH. 

\subsection{Sensitivity Analysis}
\begin{figure}[t]
    \centering
    \includegraphics[width=\linewidth]{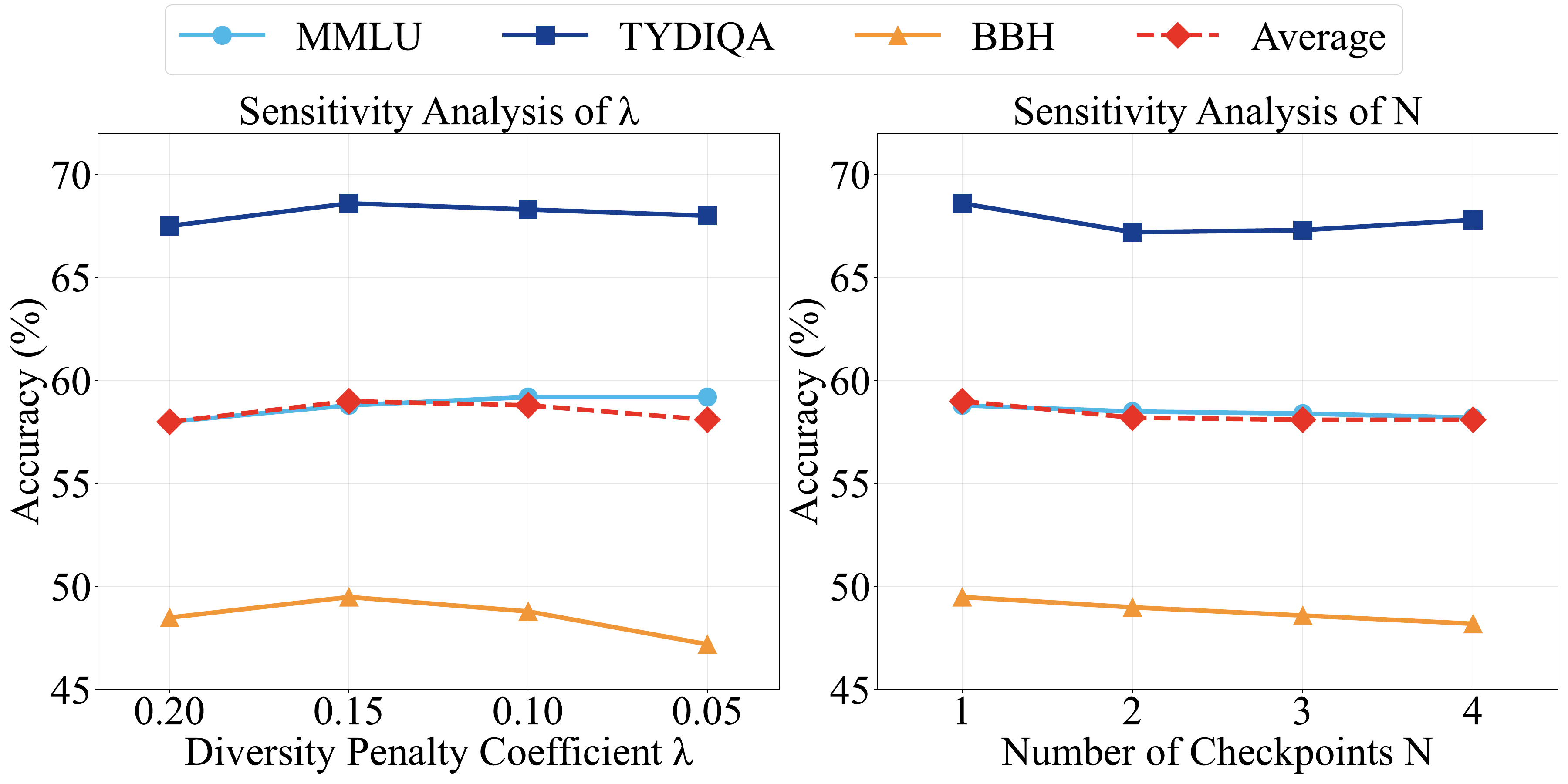}
    \caption{Sensitivity analysis on Llama3.2-3B under different diversity coefficients $\lambda$ and checkpoint numbers $N$. Average accuracy is computed over MMLU, TyDiQA, and BBH.}
    \label{fig:sensitivity}
\end{figure}

\begin{table}[t]
\setlength{\tabcolsep}{2pt}
\centering
\footnotesize
\begin{tabular}{c|cccc}
\hline
Methods & Metric & Warmup & Grad. Feat. & Selection \\
\hline

\multirow{2}{*}{LESS}
& Time 
& 11.1 h 
& 75.4 h 
& \cellcolor{blue!15}$<1$ min
\\
& Compl.
& $\mathcal{O}(|\mathcal{D}|\cdot N)$
& $\mathcal{O}(|\mathcal{D}|\cdot N)$
& $\mathcal{O}(|\mathcal{D}|\cdot|\mathcal{V}|)$
\\
\hline

\multirow{2}{*}{GIST}
& Time
& \cellcolor{green!15}2.8 h
& \cellcolor{blue!15}21.6 h
& 1.4 min
\\
& Compl.
& $\mathcal{O}(|\mathcal{D}|)$
& $\mathcal{O}(|\mathcal{D}|)$
& $\mathcal{O}(|\mathcal{D}|\cdot r)$
\\
\hline

\multirow{2}{*}{GSO-DDS}
& Time
& \cellcolor{green!15}2.8 h
& 25.8 h
& 2.5 min
\\
& Compl.
& $\mathcal{O}(|\mathcal{D}|)$
& $\mathcal{O}(|\mathcal{D}|\cdot \mathrm{T})$
& $\mathcal{O}(|\mathcal{D}|\cdot r\cdot k)$
\\
\hline
\end{tabular}
\caption{Efficiency comparison of different data selection methods.}
\label{tab:efficiency}
\end{table}

\begin{table*}[t]
\centering
\setlength{\tabcolsep}{5pt}
\footnotesize
\begin{tabular}{lccccccccc}
\toprule
\multirow{2}{*}{Component} & \multicolumn{3}{c}{Qwen2.5-1.5B} & \multicolumn{3}{c}{Llama3.2-3B} & \multicolumn{3}{c}{Llama2-7B} \\
\cmidrule(lr){2-4} \cmidrule(lr){5-7} \cmidrule(lr){8-10}
& MMLU & TyDiQA & BBH & MMLU & TyDiQA & BBH & MMLU & TyDiQA & BBH \\
\midrule
Baseline
& 62.9$\pm$0.6 & 61.2$\pm$0.5 & 44.1$\pm$0.4
& 56.1$\pm$0.4 & \cellcolor{blue!6}{69.2$\pm$0.3} & 48.0$\pm$0.5
& 51.2$\pm$0.7 & 55.8$\pm$0.6 & 41.8$\pm$0.8 \\
\addlinespace[3pt]
w/o GSO
& 63.0$\pm$0.5 & 60.7$\pm$0.5 & 43.8$\pm$0.6
& 56.5$\pm$0.5 & 68.7$\pm$0.6 & 47.6$\pm$0.7
& 51.7$\pm$0.5 & 55.3$\pm$0.5 & 41.5$\pm$0.6 \\
\addlinespace[3pt]
w/o DDS
& \cellcolor{green!6}{63.3$\pm$0.5} & 61.1$\pm$0.6 & \cellcolor{blue!6}{45.6$\pm$0.5}
& \cellcolor{green!6}{58.3$\pm$0.4} & \cellcolor{green!6}{69.0$\pm$0.6} & \cellcolor{green!6}{49.2$\pm$0.4}
& \cellcolor{blue!6}{51.9$\pm$0.5} & \cellcolor{green!6}{55.9$\pm$0.7} & \cellcolor{blue!6}{42.8$\pm$0.4} \\
\addlinespace[3pt]
Proposed
& \cellcolor{blue!6}{63.5$\pm$0.7} & \cellcolor{blue!6}{61.3$\pm$0.3} & \cellcolor{green!6}{45.5$\pm$0.4}
& \cellcolor{blue!6}{58.8$\pm$0.8} & 68.6$\pm$0.3 & \cellcolor{blue!6}{49.5$\pm$0.6}
& \cellcolor{green!6}{51.8$\pm$0.7} & \cellcolor{blue!6}{56.2$\pm$0.7} & \cellcolor{green!6}{42.5$\pm$0.5} \\
\bottomrule
\end{tabular}
\caption{Ablation study of GSO and DDS components on Qwen2.5-1.5B, Llama3.2-3B, and Llama2-7B across TyDiQA, BBH, and MMLU benchmarks.}
\label{tab:ablation}
\end{table*}

We evaluate the sensitivity of GSO-DDS to the diversity coefficient $\lambda$ and the number of checkpoints $N$. As shown in Figure~\ref{fig:sensitivity}, GSO-DDS remains stable across different configurations. See Appendix C for details.

For $\lambda$, the best average performance of 59.0 is achieved at 0.15, with balanced results across all tasks and the highest scores on TyDiQA and BBH. Setting $\lambda$ to 0.10 yields the highest MMLU score of 59.2 but slightly reduces TyDiQA and BBH performance. Increasing $\lambda$ to 0.20 decreases the average score to 58.0, while reducing it to 0.05 lowers BBH to 47.2, indicating insufficient diversity control. For $N$, one checkpoint achieves the best average score of 59.0. Performance gradually decreases as more checkpoints are used, reaching 58.1 with four checkpoints. This suggests that the initial checkpoint already captures the essential gradient features, whereas later checkpoints may introduce redundant information.


\subsection{Efficiency Analysis}
Table~\ref{tab:efficiency} compares computational efficiency under the same hardware environment. GSO-DDS is substantially faster than LESS and incurs only moderate overhead over GIST, demonstrating practical scalability.

LESS has the highest runtime because gradient feature extraction requires 75.4 hours with complexity $\mathcal{O}(|\mathcal{D}|\cdot N)$, where $N$ is the number of checkpoints. Accumulating gradients across multiple checkpoints improves influence estimation but introduces considerable overhead. GIST uses one checkpoint and reduces this stage to 21.6 hours with complexity $\mathcal{O}(|\mathcal{D}|)$. Its low-rank decomposition of validation gradients avoids multi-checkpoint accumulation. LESS and GIST complete selection in less than one minute and 1.4 minutes, with complexities $\mathcal{O}(|\mathcal{D}|\cdot|\mathcal{V}|)$ and $\mathcal{O}(|\mathcal{D}|\cdot r)$, respectively. GSO-DDS requires 25.8 hours for gradient feature extraction, slightly more than GIST but far less than LESS. The additional cost comes from perturbation-augmented robust subspace learning, whose complexity is $\mathcal{O}(|\mathcal{D}|\cdot \mathrm{T})$. These perturbations mitigate validation distribution bias with limited computational overhead. Submodular selection takes 2.5 minutes with complexity $\mathcal{O}(|\mathcal{D}|\cdot r\cdot k)$, where $k$ is the number of greedy iterations. Although slower than point-wise selection, its absolute runtime remains practical for large-scale instruction tuning.

\subsection{Ablation Study}
Table~\ref{tab:ablation} evaluates the contributions of the GSO and DDS modules across three models and three benchmarks. Here, Baseline denotes the original GIST \cite{gist} selection strategy without the proposed GSO and DSS modules, which selects examples independently according to their gradient alignment scores. On Llama3.2-3B, the full GSO-DDS method achieves the highest average score of 59.0, outperforming the baseline and both ablated variants.

Removing GSO leaves only the DDS module. On Llama3.2-3B, DDS improves MMLU from 56.1 to 56.5 but decreases TyDiQA and BBH to 68.7 and 47.6, respectively, resulting in an average score of 57.6, below the baseline score of 57.8. These results indicate that diversity-aware selection alone cannot fully address unreliable task representations caused by validation distribution bias. Removing DDS retains only the GSO module, which improves MMLU and BBH to 58.3 and 49.2 while achieving 69.0 on TyDiQA. 
However, without explicit set-level optimization, the selected subset may still contain redundant samples.

Results on Qwen2.5-1.5B and Llama2-7B further demonstrate the generality of the proposed method. GSO-DDS improves over the baseline in eight of the nine model--benchmark settings and increases the model-wise average from 56.1 to 56.8 on Qwen2.5-1.5B and from 49.6 to 50.2 on Llama2-7B. Across all nine settings, the full method achieves the highest overall average score of 55.3, compared with 55.2 for w/o DDS, 54.3 for w/o GSO, and 54.5 for the baseline.

Overall, GSO improves the robustness of task-specific gradient representations, while DDS enhances subset coverage and reduces redundancy. 

\section{Conclusion}
In this work, we propose a task-specific gradient subspace optimization and diversity-aware data selection framework to improve targeted instruction data selection from two perspectives: gradient representation learning and set-level optimization. Specifically, GSO-DDS constructs perturbation-augmented validation gradients through gradient subspace optimization and learns a more stable task-specific gradient subspace to mitigate the impact of validation distribution bias. Furthermore, GSO-DDS combines gradient influence with a Facility Location coverage objective and selects diverse training subsets through submodular optimization. Extensive experiments demonstrate that GSO-DDS consistently outperforms existing data selection methods across multiple base language models and targeted instruction tuning benchmarks. In the future, we will further explore dynamic data selection strategies and efficient scaling methods for larger language models.


\bibliography{custom}

\appendix



\end{document}